\documentclass{midl} % Include author names

\jmlrvolume{-- Under Review}
\jmlryear{2027}
\jmlrworkshop{Full Paper -- MIDL 2027 submission}
\editors{Under Review for MIDL 2027}

\usepackage{booktabs}
\usepackage{xspace}
\usepackage{multirow}

\newcommand{\method}{\textsc{SurgForecast}\xspace}

\title[SurgForecast]{SurgForecast: Motion-Aware Adaptation of Video Priors for 3D Surgical Instrument Forecasting}

\midlauthor{
  \Name{Adway Kanhere\nametag{$^{1}$}} \Email{akanher1@jhu.edu}\\
  \Name{S. Swaroop Vedula\nametag{$^{2}$}} \Email{swaroop@jhu.edu}\\
  \Name{Shameema Sikder\nametag{$^{2,3}$}} \Email{ssikder1@jhmi.edu}\\
  \Name{Vishal M. Patel\nametag{$^{1}$}} \Email{vpatel36@jhu.edu}\\
  \addr $^{1}$ Johns Hopkins University, Baltimore, USA\\
  \addr $^{2}$ Malone Center for Engineering in Healthcare, Baltimore, USA\\
  \addr $^{3}$ Wilmer Eye Institute, Johns Hopkins University, Baltimore, USA
}

\begin{document}
\maketitle

\begin{abstract}
Surgical decision-making is a process in which surgeons make several judgments driven by their intended objectives for a specific patient during surgery. Such judgments involve predicting which action follows and where each instrument will move. Existing surgical anticipation methods primarily predict future action categories or instrument motion in the image plane, rather than explicit 3D point trajectories. In this work, we explore predicting future 3D instrument motion directly from monocular surgical videos using motion forecasting and dense point maps. Our key insight is that video generation models already provide strong geometric priors for learning how objects move during interactions but are not trained for surgical data. To this end, we introduce \textit{SurgForesightTrack}, a collection of dense 3D point tracks and scene geometry curated from approximately 300 hours of laparoscopic and cataract surgery videos. We then present \method, a motion-aware adaptation of a pretrained 3D motion forecaster that leverages geometric and motion priors learned from general-domain videos. \method formulates forecasting relative to the last observed instrument position and introduces displacement-dependent supervision to address the tendency of conventional regression objectives to underestimate motion. On motion-rich windows, \method achieves the lowest reported 3D trajectory errors on MultiBypass140 and Cataract-1K. On two unseen datasets, HeiChole and CATARACTS, it reduces 2D average displacement error over LoRA-adapted MotionForesight by $3.1\%$ and $17.4\%$, respectively, without further adaptation. Our ablations show that motion-aware supervision improves motion recovery without increasing endpoint error. Our code and model will be made available at \url{https://adwaykanhere.github.io/surgforecast/} after review.
\end{abstract}


\section{Introduction}
Intraoperative decision-making is a central challenge in surgery. During a surgical procedure, surgeons must make several judgments to ensure successful patient outcomes while avoiding the risk of imminent intraoperative patient harm. Surgical navigation systems support a surgeon's decision-making by providing valuable real-time spatial information that can complement it. However, these systems are usually retrospective or online and do not anticipate future actions or possible complications that can arise during surgery. To that end, we believe that surgical guidance involves forecasting the surgeon's next move based on the current surgical scene, a non-trivial task that requires anticipating the surgeon's next action at a specific moment in the procedure. Additionally, the tissue's anticipated response depends on this instrument movement.

Prior work anticipates instrument usage from video~\citep{rivoir2020rethinking}, uses anatomy to forecast instrument movement~\citep{sarwin2025anatomy}, and estimates uncertainty in image-plane instrument trajectories~\citep{sangalli2025conformal}. DaVinciNet forecasts robot end-effector motion using visual and kinematic inputs~\citep{qin2020davincinet}. Neural-field methods reconstruct and track instruments and tissue in observed monocular clips~\citep{gerats2024neural}. More recent work predicts tool-action-specific tissue affordances~\citep{maksutova2026affordtissue}, learns object trajectories and contact from stereo surgical video for robot manipulation~\citep{chen2026surgflow}, and jointly forecasts images and instrument trajectories~\citep{huang2026towards}. SurgGMF forecasts Gaussian motion states for future scene rendering~\citep{sun2026surggmf}, while SurgWMBench studies world models for surgical motion planning~\citep{liu2026surgwmbench}. We focus instead on forecasting future 3D instrument trajectories from monocular video, using geometry estimated solely from observed frames, without robot kinematics or specified future actions.

Outside surgery, recent methods predict point trajectories in 2D~\citep{thakkar2026forecasting,baumann2026envisioning} and 3D~\citep{zhang2026molmomotion,bharadhwaj2026motionforesight}. TrackCraft3R~\citep{nam2026trackcraft3r} repurposes a video diffusion transformer for dense 3D tracking. MotionForesight~\citep{bharadhwaj2026motionforesight} extends this representation to forecasting by masking future RGB and pointmap inputs and training a lightweight adaptation of the tracker. Motion-guided learning has also been explored for surgical video understanding in SurgMotion~\citep{wu2026surgmotion}, which predicts latent features rather than explicit future 3D instrument tracks.

Our key insight is that a pretrained 3D forecaster has strong geometric priors and can be adapted to surgical video by making it explicitly motion-sensitive. In a surgical video context, surgical instruments can remain nearly stationary for part of an interaction, in which case uniform regression would favor forecasts that underestimate motion. We therefore express future predictions relative to the last observed position and weight the training loss by the displacement of each instrument point. Our results show that this improves motion recovery without adding a prediction head or conditioning on future actions. On MultiBypass140 and Cataract-1K, \method reduces 3D ADE over released MotionForesight by $16.8\%$ and $29.4\%$, respectively, on windows with substantial instrument motion. Our ablations further show that motion weighting improves motion recovery while maintaining endpoint accuracy.

In summary, we make four contributions. First, we study 3D instrument motion forecasting from passive monocular surgical video and evaluate both trajectory accuracy and motion recovery. Second, we introduce \textit{SurgForesightTrack}, a collection of dense 3D tracks and scene geometry curated from laparoscopic and cataract videos (Section~\ref{sec:data}). Third, we present \method, a motion sensitive 3D instrument forecaster using last-observation anchoring and displacement-dependent supervision without additional architectural parameters (Sections~\ref{sec:generation} and~\ref{sec:training}). Fourth, we evaluate \method across four surgical datasets and demonstrate improved 3D trajectory forecasting, generalization to unseen datasets, and the benefits of motion-aware supervision for recovering instrument motion (Sections~\ref{sec:main}, \ref{sec:ood}, and~\ref{sec:ablations}).

\section{Method}\label{sec:method}

\method predicts the future 3D motion of surgical instruments from a short video context. Instead of predicting dense future pixels, we predict how points on an instrument move in 3D space. This allows the model to focus on changes in instrument position rather than changes in only scene appearance.

\begin{figure}[t]
    \centering
    \includegraphics[width=\linewidth]{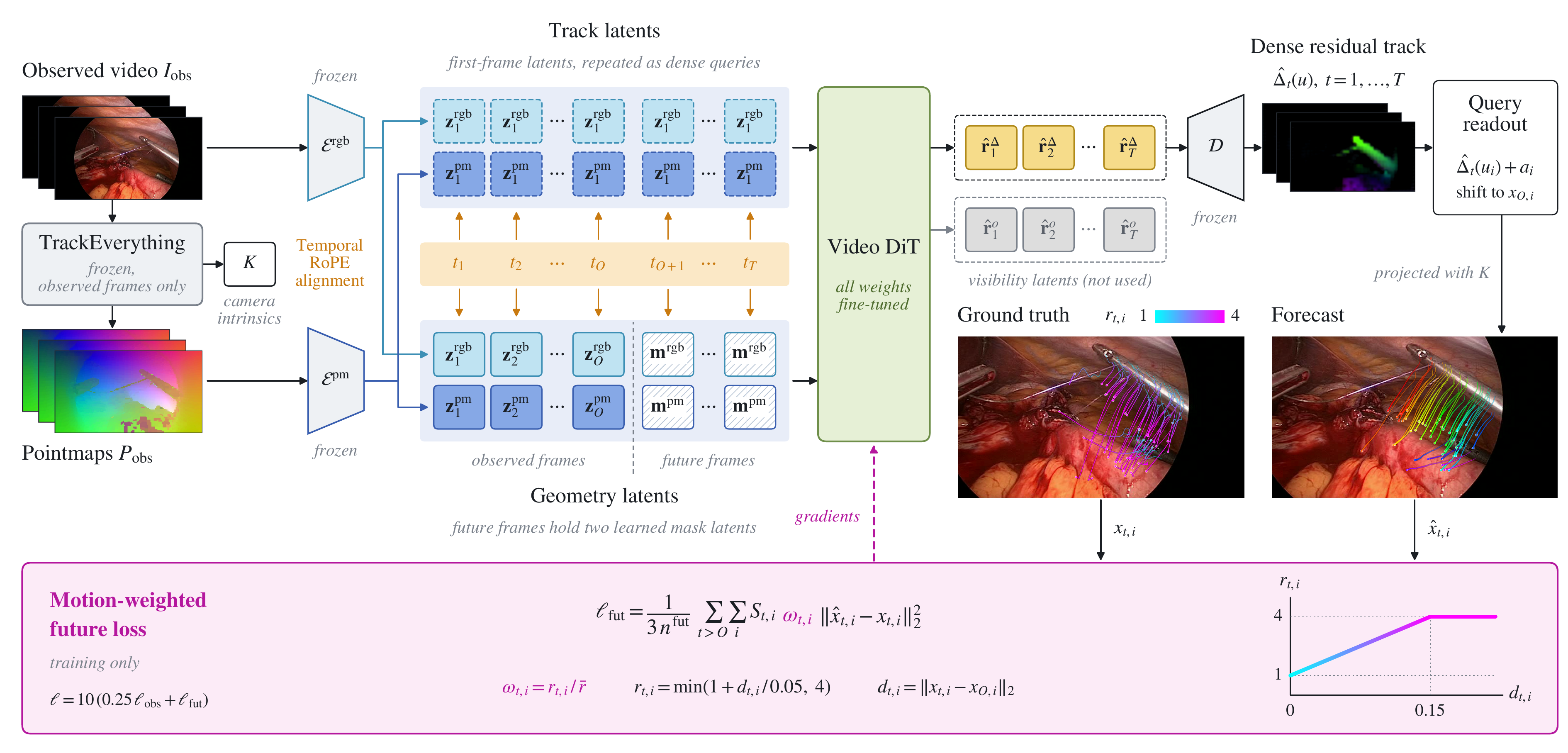}
    \caption{\textbf{Overview of \method.} Frozen codecs encode the $O=7$ observed RGB frames and pointmaps; learned mask latents replace the future inputs. The fine-tuned transformer predicts dense displacements $\Delta_t(u)$ for $T=22$ frames in one pass.  Our future loss uses normalized motion weights $\omega_{t,i}$ that are derived from the bounded raw weights $r_{t,i} \in [1, 4]$. The example is from MultiBypass140.}
    \label{fig:mainfig}
\end{figure}

We build on MotionForesight~\citep{bharadhwaj2026motionforesight}, which adapts a pretrained video transformer for dense 3D motion forecasting. 
However, MotionForesight learns by reducing trajectory error of dense tracks where the object moves. Adapting it to surgical videos is not straightforward, since in surgical videos, many instrument points move very little over a short time interval. Hence, using trajectory error alone would favor predictions that underestimate motion. To address this, we predict motion relative to the last observed instrument position and introduce a motion-sensitive training objective that gives greater weight to moving points in a scene. This allows us to adapt a pretrained forecaster to surgical video without introducing additional architectural parameters. The full training pipeline is shown in Figure~\ref{fig:mainfig}.

\subsection{Problem formulation}\label{sec:setup}

Given $O$ observed RGB frames and their corresponding 3D pointmaps, we aim to predict the future positions of $N$ points on a surgical instrument. Let us denote the observed context by
\begin{equation}
    I_{\mathrm{obs}} = \{I_t\}_{t=1}^{O},
    \qquad
    P_{\mathrm{obs}} = \{P_t\}_{t=1}^{O},
\end{equation}
where $P_t \in \mathbb{R}^{H \times W \times 3}$ represents the scene geometry at time $t$. Query points are sampled from the instrument mask in the first frame (Section~\ref{sec:data}). We express pointmaps and trajectories in the camera coordinate system of the last observed frame and normalize them using a center $c_w$ and scale $a_w > 0$, computed exclusively from the observed pointmaps of window $w$.

Let $x_{t,i} \in \mathbb{R}^3$ denote the normalized reference position of query $i$ at time $t$. Our goal is to predict $\widehat{x}_{t,i} \in \mathbb{R}^3$ for $i=1,\ldots,N$ and $t=O+1,\ldots,T$. We use $T=22$ frames at $5\,\mathrm{Hz}$, with $O=7$ observed frames and $15$ future frames, corresponding to $1.2\,\mathrm{s}$ of observed context and a $3.0\,\mathrm{s}$ forecasting horizon.

We distinguish reference trajectories $x_{t,i}$ from observed trajectories $x^{\mathrm{obs}}_{t,i}$, which are estimated using only the observed frames. We use $S_{t,i} \in \{0,1\}$ to indicate valid, visible, and finite reference positions and supervise only supported targets.

\subsection{Data curation: dense 3D tracks from surgical videos}\label{sec:data}

We construct \textit{SurgForesightTrack} from MultiBypass140~\citep{Lavanchy2024} and Cataract-1K~\citep{ghamsarian2024cataract}, covering laparoscopic and cataract surgery.

\paragraph{Instrument masks.}
For MultiBypass140, we extract connected components from instrument masks predicted by ATLAS~\citep{de2026atlas}, and for Cataract-1K, we use the DETR~\citep{carion2020end} model from SASVi~\citep{sivakumar2025sasvi}.

\paragraph{Query selection.}
We select query points within the first-frame instrument mask, eroded by two pixels to reduce boundary errors. For cataract instruments, we additionally initialize up to 64 seed points with a minimum separation of three pixels. When an instrument reaches the detected pupil, half of the seeds are placed within the pupil mask dilated by five pixels. We also retain dense tracks that start within the instrument. To reduce tracking errors, we remove points that leave the instrument mask during supported observed frames. 

\paragraph{3D motion supervision.}
We obtain pseudo-ground-truth 3D trajectories and visibility
masks by running TrackEverything~\citep{jain2026trackeverything}
on complete video segments. For forecasting, we reconstruct
the geometry independently using only the observed frames.
Camera poses, track anchors, and normalization statistics
for the forecasting inputs are obtained from this observed
context.

\subsection{Adapting pretrained video priors}\label{sec:encoding}

We retain MotionForesight~\citep{bharadhwaj2026motionforesight}'s tracking and forecasting representation while adapting the transformer to surgical video. For observed frames, frozen RGB and pointmap encoders produce appearance and geometry latents. For future frames, we replace both inputs with learned mask latents:
\begin{equation}
    z_t =
    \begin{cases}
        [E_{\mathrm{rgb}}(I_t); E_{\mathrm{pm}}(P_t)], & t \leq O,\\
        [m_{\mathrm{rgb}}; m_{\mathrm{pm}}],           & t > O.
    \end{cases}
    \label{eq:masked-context}
\end{equation}
Here, $E_{\mathrm{rgb}}$ and $E_{\mathrm{pm}}$ are the pretrained encoders, and $m_{\mathrm{rgb}}$ and $m_{\mathrm{pm}}$ are trainable mask latents.

The transformer backend processes all 22 frames of video context at a model resolution of $320 \times 576$. Then, the frozen track decoder converts its output into $\Delta_t(u) \in \mathbb{R}^3$, where $\Delta_t(u)$ describes the motion of the scene point at the first frame pixel $u$ to time $t$.

\subsection{Forecasting relative to the last observation}\label{sec:generation}

For a query point $i$ at first-frame pixel $u_i$, we first obtain its trajectory by bilinearly sampling the dense displacement field:
\begin{equation}
    \widetilde{x}_{t,i} = a_i + \Delta_t(u_i),
    \label{eq:own-anchor}
\end{equation}
where $a_i$ is the first-frame position of the observed query track, or the corresponding pointmap position if the track anchor is invalid.

We then anchor future predictions to the last observed position:
\begin{equation}
    \widehat{x}_{t,i}
    =
    x^{\mathrm{obs}}_{O,i}
    + \left(
        \widetilde{x}_{t,i} - \widetilde{x}_{O,i}
    \right),
    \qquad t > O.
    \label{eq:reanchor}
\end{equation}
This removes the localization offset at the last observation and focuses the forecast on future displacement. We apply re-anchoring when the observed anchor is valid and otherwise retain $\widetilde{x}_{t,i}$. The same formulation is used during training and inference, and all future positions are predicted in a single forward pass.

\subsection{Motion-aware supervision}\label{sec:training}

\paragraph{Displacement-dependent weighting.}
We measure displacement from the stored reference position at the last observed frame: $d_{t,i} = \|x_{t,i} - x_{O,i}\|_2$. We assign a bounded weight to each target and normalize the weights within each window:
\begin{equation}
    r_{t,i} = \min\left(1 + \frac{d_{t,i}}{\delta},\, r_{\max}\right),
    \qquad
    \omega_{t,i} = \frac{n_w^{\mathrm{fut}} r_{t,i}}{\sum_{t'>O,j} S_{t',j} r_{t',j}},
    \label{eq:motion-weight}
\end{equation}
where $\delta = 0.05$, $r_{\max} = 4$, and $n_w^{\mathrm{fut}} = \sum_{t>O,i} S_{t,i}$.

Normalization gives a mean weight of one over supported future
targets. Motion weights use the stored reference coordinates
at frame $O$, including invisible points and zero-filled
invalid positions. The weights are used only during training.

\paragraph{Forecasting objective.}
We retain the decoded coordinate-space objective of MotionForesight, with separate terms for observed and future positions:
\begin{equation}
    \ell_{\mathrm{obs},w}
    = \frac{\sum_{t \leq O, i} S_{t,i} \|\widetilde{x}_{t,i} - x_{t,i}\|_2^2}{3\max(n_w^{\mathrm{obs}},1)},
    \quad
    \ell_{\mathrm{fut},w}
    = \frac{\sum_{t > O, i} S_{t,i} \omega_{t,i} \|\widehat{x}_{t,i} - x_{t,i}\|_2^2}{3 n_w^{\mathrm{fut}}},
    \label{eq:observed-loss}
\end{equation}
where $n_w^{\mathrm{obs}} = \sum_{t \leq O, i} S_{t,i}$. Windows without supported future targets are excluded. Following MotionForesight, we combine the loss terms as $\ell_w = 10\left(0.25\,\ell_{\mathrm{obs},w} + \ell_{\mathrm{fut},w}\right)$.

\paragraph{Procedure-balanced training.}
Let $P_d$ be the number of training procedures in dataset $d$ and $n_{d,p}$ the number of windows from procedure $p$. For window $w$ from procedure $p$ of dataset $d$, we define
\begin{equation}
    \alpha_w = \frac{1}{2 P_d n_{d,p}},
    \qquad
    \mathcal{L} = \sum_w \alpha_w \ell_w.
    \label{eq:example-weight}
\end{equation}
This assigns equal total weight to each dataset and to each procedure within a dataset. 
% For a minibatch $\mathcal{B}$, the objective is estimated as $(N_{\mathrm{train}} / |\mathcal{B}|) \sum_{w \in \mathcal{B}} \alpha_w \ell_w$. 
Validation and test metrics are computed without motion weighting.

\section{Experiments}\label{sec:experiments}

\subsection{Datasets and evaluation setup}\label{sec:eval_setup}

\paragraph{Datasets.}
MultiBypass140~\citep{Lavanchy2024} contains 140 laparoscopic gastric bypass procedures from two centers. We use 80 procedures for training, 11 for validation, and 40 for testing, leaving nine reserved procedures unused. For Cataract-1K~\citep{ghamsarian2024cataract}, we use 801 videos, with 641 for training, 80 for validation, and 80 for testing. All windows from a procedure belong to the same split. For out-of-distribution evaluation, we use HeiChole~\citep{wagner2023comparative} and CATARACTS~\citep{al2019cataracts}, without using either dataset to train or adapt the forecasters. The evaluated motion subgroup contains 84 windows from 24 HeiChole videos and 177 windows from 49 CATARACTS videos.

\paragraph{Baselines.}
We compare with two 2D motion forecasters, FMiW~\citep{thakkar2026forecasting} and MYRIAD~\citep{baumann2026envisioning}, and two 3D motion forecasters, MolmoMotion~\citep{zhang2026molmomotion} and MotionForesight~\citep{bharadhwaj2026motionforesight}. Each model is evaluated using its released weights and after low-rank adaptation (LoRA)~\citep{hu2021lora} on surgical data. We use rank 64 for FMiW and MYRIAD, and rank 32 for MolmoMotion and MotionForesight.

\paragraph{Implementation.}
We train using AdamW~\citep{loshchilov2017decoupled} with learning rates of $10^{-4}$ for the transformer and $2 \times 10^{-5}$ for the input and output projections and mask latents. Training uses a batch size of 128 and 1,457 optimization steps. We use 50 warmup steps followed by cosine learning-rate decay.

\subsection{Evaluation protocol}\label{sec:metrics}

\paragraph{Motion-rich evaluation.}
Surgical instruments often remain nearly stationary over short intervals, making aggregate trajectory error less informative about motion forecasting. We therefore evaluate a post-hoc subgroup of windows with substantial reference instrument motion. For each window, we evaluate eight shared instrument queries. Following three-frame temporal smoothing, we identify moving points based on their peak excursion from the last observed position over a $1.8\,\mathrm{s}$ horizon. We thus retain windows with at least five moving points in the query window. This process is done only for building our evaluation, and it does not affect the information provided to the forecaster.

\paragraph{Trajectory accuracy.}
We evaluate average displacement error (ADE), final displacement error (FDE), and percentage within threshold (PWT). For evaluation, predicted displacements are rescaled using the
median ratio of reference to observed depths at frame $O$ and
anchored at the corresponding reference positions. This
reference-assisted alignment is used only for scoring and
does not affect the forecasting inputs. We compute 2D errors by projecting predicted and reference trajectories using the reference camera intrinsics at the last observed frame, with pixel distances normalized to a 640-pixel image diagonal. We report 3D errors in uncalibrated reference scene units ($10^{-3}$ in Table~\ref{tab:main}). PWT measures the percentage of predictions within eight normalized pixels of the reference position at $1.8\,\mathrm{s}$. For in-domain comparisons, ADE and FDE are evaluated over $2.0\,\mathrm{s}$ for all 3D forecasters, $0.9\,\mathrm{s}$
for MYRIAD, and $1.88\,\mathrm{s}$ for FMiW. OOD evaluation and motion-weighting ablations use a common $1.8\,\mathrm{s}$ horizon.

\paragraph{Motion recovery.}
To evaluate the effect of motion-aware supervision, we additionally measure motion recovery in our ablation studies following~\citet{bharadhwaj2026motionforesight}. MoveF1 measures how accurately the model identifies moving points, while MoveIoU measures agreement between predicted and reference motion excursions. The dynamics quality score (DQS) combines trajectory-vector overlap with moving-point identification. We also report the motion ratio $r$, which measures predicted motion magnitude relative to reference motion magnitude. A ratio below one indicates underestimated motion, while a ratio above one indicates overestimated motion.

\section{Results}

\subsection{Comparison with existing forecasters}\label{sec:main}

Table~\ref{tab:main} compares \method with existing 2D and 3D motion forecasters on windows with substantial instrument motion.

\paragraph{Effect of surgical adaptation.}
Adapting pretrained forecasters to surgical video reduces the overall displacement errors across both in-domain datasets, thus suggesting that general-domain motion priors alone are insufficient for forecasting surgical instrument motion.

\paragraph{3D trajectory forecasting.}
\method achieves the lowest reported 3D ADE and FDE on both datasets. Compared with released MotionForesight, \method reduces 3D ADE by $16.8\%$ on MultiBypass140 and $29.4\%$ on Cataract-1K. It also improves upon LoRA-adapted MotionForesight across all reported metrics.

\paragraph{2D trajectory forecasting.}
Although MYRIAD achieves lower 2D ADE on both datasets, its forecasts cover a substantially shorter temporal horizon. On Cataract-1K, \method achieves the lowest reported 2D FDE and the highest PWT. On MultiBypass140, it achieves competitive PWT while also forecasting trajectories in 3D.

\begin{figure}[t]
    \centering
    \includegraphics[width=0.95\linewidth]{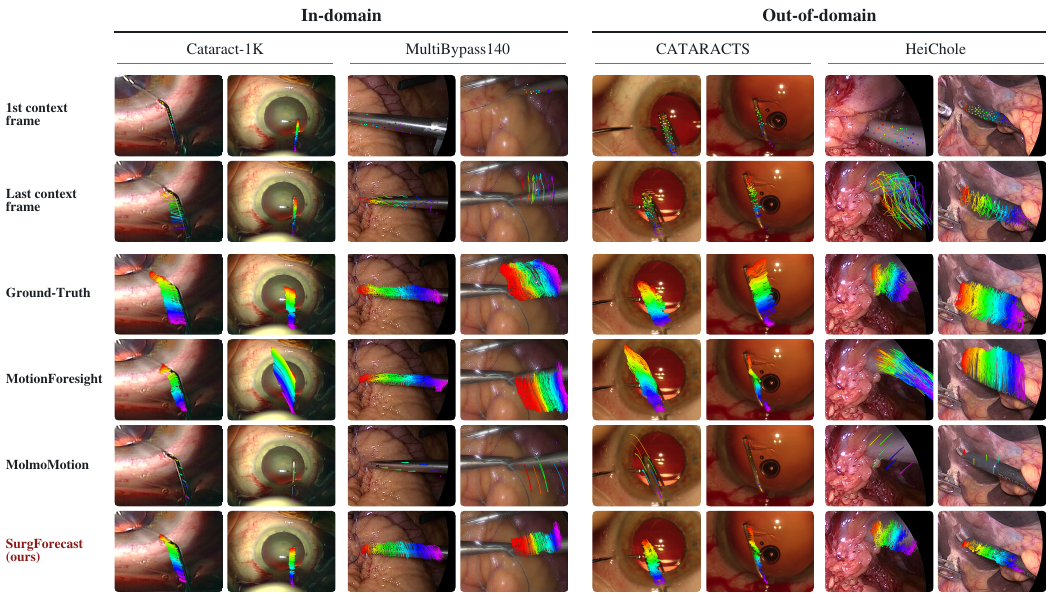}
    \caption{\textbf{Qualitative comparison in and out of domain.} Columns show two test windows from each training dataset (Cataract-1K, MultiBypass140) and two windows from each unseen dataset (CATARACTS, HeiChole).}
    \label{fig:qualitative_forecasts}
\end{figure}

Overall, these results demonstrate the benefits of adapting pretrained geometric motion representations to surgical video. Figure~\ref{fig:qualitative_forecasts} provides qualitative comparisons across laparoscopic and cataract surgery videos.

\begin{table}[!htbp]
    \centering
    \caption{\textbf{Comparison with existing forecasters.}
    Evaluation on in-domain windows with at least five of eight queries exhibiting reference motion of at least 8 pixels. ADE and FDE horizons are 2.0 s for all 3D forecasters, 0.9 s for MYRIAD, and 1.88 s for FMiW. PWT is the percentage within 8 normalized pixels at $1.8\,\mathrm{s}$. ZS: zero-shot; FT: full fine-tuning; MM: MolmoMotion; MF: MotionForesight. Best displayed values are in bold.}
    \label{tab:main}
    \begingroup
    \setlength{\tabcolsep}{1.25pt}
    \begin{tabular}{@{}llcccccccccc@{}}
        \toprule
        & & \multicolumn{5}{c}{MultiBypass140}
          & \multicolumn{5}{c}{Cataract-1K} \\
        \cmidrule(lr){3-7}
        \cmidrule(lr){8-12}
        & & \multicolumn{2}{c}{ADE$\downarrow$}
          & \multicolumn{2}{c}{FDE$\downarrow$}
          & PWT$\uparrow$
          & \multicolumn{2}{c}{ADE$\downarrow$}
          & \multicolumn{2}{c}{FDE$\downarrow$}
          & PWT$\uparrow$ \\
        \cmidrule(lr){3-4}
        \cmidrule(lr){5-6}
        \cmidrule(lr){8-9}
        \cmidrule(lr){10-11}
        Method & Adapt.
        & 2D & 3D & 2D & 3D & \%
        & 2D & 3D & 2D & 3D & \% \\
        \midrule
        \multirow{2}{*}{FMiW}
        & ZS
        & 29.92 & -- & 47.37 & -- & 21.08
        & 20.49 & -- & 30.54 & -- & 28.11 \\
        & LoRA
        & 29.65 & -- & 46.87 & -- & \textbf{22.36}
        & 19.68 & -- & 29.51 & -- & 29.09 \\

        \multirow{2}{*}{MYRIAD}
        & ZS
        & 50.34 & -- & 102.18 & -- & --
        & 41.56 & -- & 95.81 & -- & -- \\
        & LoRA
        & \textbf{23.83} & -- & \textbf{40.25} & -- & --
        & \textbf{17.49} & -- & 28.46 & -- & -- \\

        \multirow{2}{*}{MM}
        & ZS
        & 43.25 & 75.21 & 76.94 & 134.48 & 21.41
        & 27.36 & 39.37 & 40.00 & 61.76 & 27.57 \\
        & LoRA
        & 33.71 & 55.56 & 54.26 & 91.35 & 18.94
        & 23.72 & 31.44 & 38.56 & 50.32 & 26.50 \\

        \multirow{2}{*}{MF}
        & ZS
        & 39.81 & 64.48 & 63.78 & 103.90 & 17.59
        & 29.17 & 35.50 & 49.31 & 57.49 & 20.28 \\
        & LoRA
        & 32.62 & 55.72 & 51.89 & 89.89 & 20.98
        & 20.68 & 27.03 & 29.12 & 37.99 & 28.68 \\

        \midrule
        \textbf{\method} & FT
        & 30.90 & \textbf{53.62}
        & 49.13 & \textbf{87.17} & 22.23
        & 19.19 & \textbf{25.08}
        & \textbf{26.37} & \textbf{34.84}
        & \textbf{30.40} \\
        \bottomrule
    \end{tabular}
    \endgroup
\end{table}

\subsection{Out-of-distribution generalization}\label{sec:ood}

We evaluate \method on HeiChole and CATARACTS without further adaptation to study whether learned surgical motion priors transfer to unseen datasets. We create reference tracks using the same pipeline as the training data, while forecasting inputs are reconstructed solely from observed frames to ensure that no future information is provided to the model. Table~\ref{tab:ood} shows that \method improves upon LoRA-adapted MotionForesight and MolmoMotion across all reported metrics on both datasets.

Compared with MotionForesight-LoRA, \method reduces 2D ADE by $3.1\%$ on HeiChole and $17.4\%$ on CATARACTS. The corresponding reductions in 3D ADE are $4.1\%$ and $17.3\%$, respectively. We also observe improvements in PWT from $11.25\%$ to $13.22\%$ on HeiChole and from $20.68\%$ to $24.43\%$ on CATARACTS.

These results show that adapting pretrained geometric motion priors to surgical video improves forecasting beyond the training distribution, with larger improvements observed on the unseen cataract surgery dataset.

\begin{table}[!htbp]
    \centering
    \caption{\textbf{Out-of-distribution generalization.}
    Surgical adapted forecasters evaluated on the same motion subgroup selection criteria as Table~\ref{tab:main}. Best displayed values are in bold.}
    \label{tab:ood}
    \begin{tabular}{@{}lccccc@{}}
        \toprule
        Method
        & ADE$_{\mathrm{2D}}\downarrow$
        & ADE$_{\mathrm{3D}}\downarrow$
        & FDE$_{\mathrm{2D}}\downarrow$
        & FDE$_{\mathrm{3D}}\downarrow$
        & PWT$\uparrow$ \\
        \midrule
        \multicolumn{6}{@{}l}{\textit{HeiChole (All 24 released training videos)}} \\
        MotionForesight (LoRA)
        & 45.56 & 0.06229 & 61.45 & 0.08165 & 11.25 \\
        MolmoMotion (LoRA)
        & 50.06 & 0.06559 & 70.70 & 0.09183 & 10.74 \\
        \textbf{\method (ours)}
        & \textbf{44.15} & \textbf{0.05971}
        & \textbf{60.42} & \textbf{0.07912}
        & \textbf{13.22} \\
        \midrule
        \multicolumn{6}{@{}l}{\textit{CATARACTS (49 released videos)}} \\
        MotionForesight (LoRA)
        & 27.30 & 0.02401 & 33.76 & 0.02998 & 20.68 \\
        MolmoMotion (LoRA)
        & 31.47 & 0.02817 & 44.12 & 0.03907 & 16.81 \\
        \textbf{\method (ours)}
        & \textbf{22.56} & \textbf{0.01985}
        & \textbf{27.59} & \textbf{0.02430}
        & \textbf{24.43} \\
        \bottomrule
    \end{tabular}
\end{table}

\subsection{Effect of motion-aware supervision}\label{sec:ablations}

Table~\ref{tab:ablations} compares \method with uniform full fine-tuning and a variant that fuses intermediate transformer representations.

\paragraph{Motion-weighted supervision.}
Compared with uniform full fine-tuning, motion weighting improves all reported motion metrics on both datasets. MoveF1 increases from $0.38$ to $0.43$ on MultiBypass140 and from $0.23$ to $0.27$ on Cataract-1K. The motion ratio improves from $0.24$ to $0.27$ on MultiBypass140 and from $0.26$ to $0.28$ on Cataract-1K, indicating that motion weighting reduces the tendency of the forecaster to underestimate instrument motion. These improvements are accompanied by slightly lower endpoint errors on both datasets. This suggests that emphasizing moving points can improve motion recovery without increasing endpoint error.

\paragraph{Comparison with layer fusion.}
We also evaluate adding more learned attention over transformer blocks (26 to 30) by fusing their features together, which introduces 14.2M additional trainable parameters. \method matches or improves upon all reported metrics of this variant without introducing additional architectural parameters. These comparisons are based on individual training runs and do not establish robustness across training seeds.

\begin{table}[!htbp]
    \centering
    \caption{\textbf{Effect of motion supervision.}
    Same subgroup as Table~\ref{tab:main}, evaluated at $1.8\,\mathrm{s}$. All configurations use seven observed frames, full fine-tuning, share last-observation anchoring, and procedure-balanced training. Uniform loss follows \citet{bharadhwaj2026motionforesight}. Best displayed values, including ties, are in bold.}
    \label{tab:ablations}
    \begingroup
    \setlength{\tabcolsep}{1.25pt}
    \begin{tabular}{@{}lcccccccccc@{}}
        \toprule
        & \multicolumn{5}{c}{MultiBypass140}
        & \multicolumn{5}{c}{Cataract-1K} \\
        \cmidrule(lr){2-6}
        \cmidrule(lr){7-11}
        Configuration
        & \shortstack{$\mathrm{FDE}_{\mathrm{2D}}$\\$\downarrow$}
        & \shortstack{F1\\$\uparrow$}
        & \shortstack{IoU\\$\uparrow$}
        & \shortstack{DQS\\$\uparrow$}
        & \shortstack{$r$\\$\to 1$}
        & \shortstack{$\mathrm{FDE}_{\mathrm{2D}}$\\$\downarrow$}
        & \shortstack{F1\\$\uparrow$}
        & \shortstack{IoU\\$\uparrow$}
        & \shortstack{DQS\\$\uparrow$}
        & \shortstack{$r$\\$\to 1$} \\
        \midrule
        Uniform FT
        & 43.27 & 0.38 & 0.21 & 0.14 & 0.24
        & 25.62 & 0.23 & 0.21 & 0.11 & 0.26 \\

        \quad + Layer fusion
        & 43.41 & 0.40 & 0.22 & \textbf{0.15} & 0.26
        & 25.56 & 0.26 & \textbf{0.23}
        & \textbf{0.13} & 0.27 \\

        \midrule
        \textbf{\method}
        & \textbf{43.13}
        & \textbf{0.43}
        & \textbf{0.23}
        & \textbf{0.15}
        & \textbf{0.27}
        & \textbf{25.27}
        & \textbf{0.27}
        & \textbf{0.23}
        & \textbf{0.13}
        & \textbf{0.28} \\
        \bottomrule
    \end{tabular}
    \endgroup
\end{table}

\section{Conclusion}\label{sec:conclusion}

We studied 3D surgical instrument motion forecasting from monocular video and presented \method, a motion-aware adaptation of a pretrained video-based motion forecaster. Our results show that geometric motion priors learned from general-domain videos can be adapted to surgical scenes through displacement-dependent supervision. On windows with substantial instrument motion, \method achieves improved 3D trajectory accuracy on MultiBypass140 and Cataract-1K and generalizes to unseen laparoscopic and cataract surgery datasets. Our ablations show that emphasizing moving points during training improves motion recovery without sacrificing endpoint accuracy or introducing additional architectural parameters.

Our approach has limitations. First, we rely on automatically estimated 3D trajectories rather than manually annotated ground truth. Our evaluation
therefore measures forecast accuracy relative to estimated reference geometry, using reference-assisted scale alignment and anchoring rather than absolute metric localization. Although motion weighting reduces motion underestimation, we notice that recovering very fast and complex instrument motion still remains challenging. Furthermore, our method predicts a single future, even when several instrument trajectories may be possible. Our evaluation also does not establish clinical utility or real-time performance. Future work will investigate multiple plausible forecasts, conditioning on surgical objectives, and real-time inference towards intraoperative surgical guidance.

\clearpage
\midlacknowledgments{We would like to thank Homanga Bharadhwaj and Yash Jangir for their valuable guidance. This work was supported by grants from the National Institutes of Health, U.S.A.; NIH 1R01EB038734 and NIH 1R01EY033065. The content is solely the responsibility of the authors and does not necessarily represent the official views of the National Institutes of Health. This study was supported by an unrestricted grant from Research to Prevent Blindness to the Wilmer Eye Institute. Extra compute was generously provided by the NSF ACCESS program on the NCSA DeltaAI cluster.}

\bibliography{surg_bib}
\end{document}